\documentclass[runningheads]{llncs}

\usepackage[T1]{fontenc}
\usepackage{graphicx}
\usepackage{cite}
\usepackage{amsmath}
\usepackage{booktabs}
\usepackage{pifont}
\usepackage{multirow}
\usepackage{float}
\usepackage{hyperref}
\hypersetup{colorlinks,
linkcolor=red,
urlcolor=magenta,}
\usepackage{units}
\usepackage{amssymb}
\usepackage[dvipsnames]{xcolor}

\usepackage{color}

\def\name{DualSight}
\title{\name{}: Learning to Disentangle Artifact and Semantic Features for Detection of Diffusion-Generated Images}

\begin{document}
\titlerunning{DualSight}
\author{Ahmed Abdullah\inst{1,*} \and
Nikolas Ebert\inst{1,*} \and
Oliver Wasenmüller\inst{1}}

\authorrunning{A. Abdullah, N.Ebert et al.}
\institute{\textsuperscript{1}Mannheim University of Applied Sciences, Germany \\
\email{\{a.abdullah,n.ebert,o.wasenmueller\}@th-mannheim.de}}
\maketitle              % typeset the header of the contribution

\def\thefootnote{*}\footnotetext{equal contribution}\def\thefootnote{\arabic{footnote}}

\begin{abstract}

Recent advances in AI-based image generation, particularly in diffusion-based methods, have produced powerful and easily-accessible tools that can be exploited for misinformation and fraud.
Detecting diffusion-generated and -inpainted images, especially from rapidly evolving latent diffusion models (LDMs), remains highly challenging due to their ability to produce photorealistic forgeries.
We present \name{}, a parallel architecture that disentangles semantic cues from generation artifacts through a dual-branch encoder and a progressive local-to-global feature decoder.
The semantic branch leverages a CLIP-pretrained vision encoder fine-tuned via low-rank adaptation, ensuring strong generalization to unseen diffusion models. 
The artifact branch employs a hierarchical encoder trained on a content-agnostic image representation using static filters, capturing subtle generation artifacts.
On the OpenSDI benchmark, \name{} surpasses the recent state-of-the-art by over 10\% absolute mean F1 score.
Moreover, our method demonstrates excellent performance in limited-data settings, reaching over 80\% accuracy using only 5\% of the training data.
Our code is publicly available at \url{https://github.com/CeMOS-IS/dualsight}.

\end{abstract}
    
\section{Introduction}
\label{sec:intro}

The landscape of image forgery and manipulation tools is changing rapidly. Before the advent of AI-driven image generation, forgeries were typically created through manual editing with specialized software, requiring expertise and substantial effort.
This presented a significant barrier for malicious actors to achieve the desired effect on the target image. 

Today, the emergence of advanced image generation architectures \cite{karras2019style, karras2020trainingsg2, ho2020ddpm, rombach2022ldm, van2017vqvae, razavi2019vqvae2, flux2024} has dramatically lowered the barrier for producing realistic image forgeries, often requiring nothing more than a simple text prompt \cite{rombach2022ldm, flux2024}. Moreover, the ability to generate content across virtually any image domain (e.g. human faces \cite{karras2019style}, text-in-image \cite{flux2024}) has significantly expanded the attack surface and possible scale for misinformation and fraud.

Among image generators, latent diffusion models (LDMs) \cite{rombach2022ldm, flux2024} have risen as the dominant class. Beyond text-to-image generation, LDMs enable powerful manipulations, such as inpainting, where only specified regions of a target image are modified \cite{zhuang2024powerpaintinpaint, xie2023smartbrushinpaint}. Consequently, inpainted images are more difficult to detect than fully-generated images, as only a fraction of the pixels may contain artifacts. As LDMs continue to progress in both realism and accessibility, distinguishing between real and generated imagery has become an urgent open challenge. Taking the above into account, many works in the field of deepfake detection follow the simple yet effective paradigm of binary real/fake classification \cite{wang2020cnn, ojha2023unifd, tan2024npr}. Other works take a step further and train to segment possible inpainted regions within a given image \cite{wang2025opensdi, chen2021mvssnet, kwon2022catnet, liu2022psccnet, wang2022objectformer}. While previous works have demonstrated their effectiveness in detecting images sourced from generative adversarial networks (GANs) \cite{wang2020cnn, koutlis2024rine, ojha2023unifd}, they struggle to generalize to unseen LDMs, especially in the inpainting domain \cite{wang2025opensdi}.

\begin{figure*}[t]
\centering
\includegraphics[width=\linewidth]{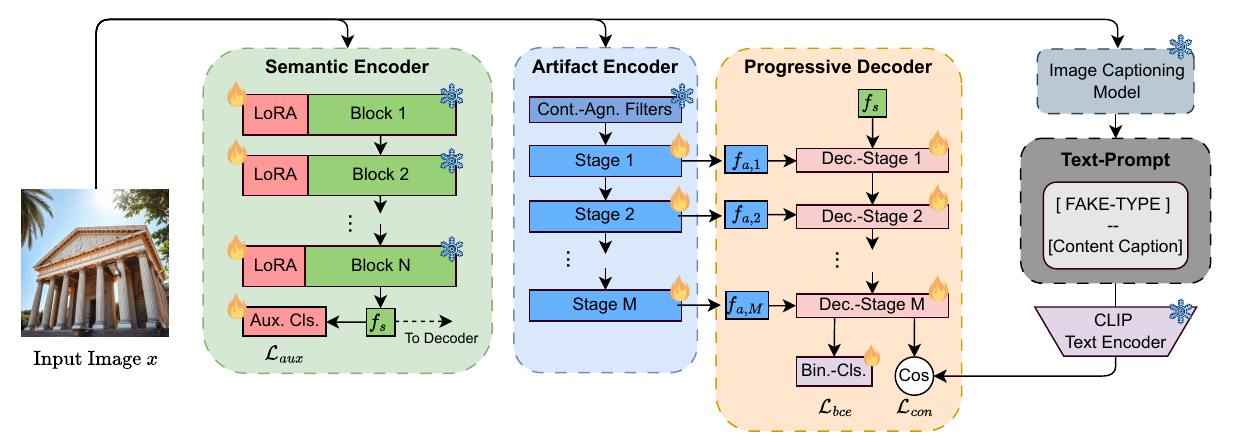}
\caption{\name{} Overview. To disentangle semantic-artifact features, we propose a dual-encoder approach with a progressive fusion decoder. First, a semantic feature vector \(f_{s}\) is extracted via LoRA-tuned \cite{zanella2024loravit} CLIP ViT \cite{radford2021clip, dosovitskiy2021vit}. Next, the input image is passed through a set of non-trainable content-agnostic filters, after which a set of $M$ artifact feature vectors \(F_{a}=\{f_{a,1},...,f_{a,M}\}\) is extracted from the filtered input image. Lastly, the progressive decoder fuses \(f_{s}\) with the extracted artifact features \(F_{a}\) by utilizing cross-attention. In addition to calculating the binary classification score, the fused feature vector is used to compute the cosine similarity between it and the text feature vector encoded from the text prompt for contrastive learning.}
\label{fig:method}
\end{figure*}

We hypothesize that poor generalization stems from relying on a single representation, as the network design may overemphasize either RGB information or low-level artifacts, thereby discarding important clues. To achieve generalizable detection, we find it crucial to decouple semantic RGB information from such artifacts. To this end, we propose a dual-encoder approach that separates semantic and artifact feature learning. Our method combines two complementary branches:
a CLIP-based semantic encoder \cite{radford2021clip, dosovitskiy2021vit}, fine-tuned with Low-Rank Adaptation (LoRA) \cite{zanella2024loravit} for generalization across unseen models, and an artifact encoder operating with content-agnostic filters, trained to capture low-level generation traces.
The resulting features are fused through a progressive fusion decoder, which uses cross-attention to refine semantic embeddings with artifact cues from a local-to-global context. The model is trained with a combination of binary classification and image-text contrastive learning objectives for better feature alignment (Figure \ref{fig:method}).

Our key contributions are as follows:
We introduce \name{}, a dual-encoder architecture explicitly disentangling semantic and artifact features for detecting LDM-generated and -inpainted images.
We design a progressive transformer decoder that fuses semantic and artifact features via local-to-global cross-attention, yielding a highly discriminative embedding space.
We establish new state-of-the-art performance on the OpenSDI benchmark \cite{wang2025opensdi}, surpassing existing methods by a large margin. Moreover, we demonstrate strong data efficiency, achieving over 80\% accuracy with only 5\% of the training data, therefore providing a robust framework for detecting the next generation of diffusion-based manipulations. 
A code release is planned upon acceptance.

\section{Related Works}
\label{sec:related_works}

\textbf{CLIP in Deepfake Detection}.
Early works for deepfake detection utilized finetuned baseline CNN classifiers \cite{wang2020cnn, zhang2019detecting}. At the time, GAN models were at the forefront of image generation \cite{karras2019style, brockbiggan, karras2018progressiveprogan}, and diffusion-based models \cite{ho2020ddpm, rombach2022ldm, dhariwal2021diffusionadm} were yet to reach their current performance. Later on, research has shown that baseline CNN classification is not as effective on the emerging diffusion family of image generators \cite{ojha2023unifd}, and proposed leveraging the embedding space of the CLIP visual encoder \cite{radford2021clip} for feature extraction. Since the CLIP ViT \cite{dosovitskiy2021vit} encoder is pretrained on a contrastive learning objective, its respective embedding space allows for a higher degree of generalization, and offers a wider separation between the distributions of generated image and real image features. Recent works \cite{tan2025c2pclip, smeu2025declip, wang2025opensdi, koutlis2024rine, liu2024forgeryfatformer} iterate on this design and achieve improvements in generalization. C2P-CLIP \cite{tan2025c2pclip} uses Low-Rank-Adaptation \cite{zanella2024loravit, hulorallm} as a finetuning strategy, along with distinct real/fake text captions, to align the feature space of the CLIP ViT for deepfake detection without overfitting on the training data. RINE \cite{koutlis2024rine} concatenates and projects different class tokens and estimates the token importance based on a score from a trainable module. Targeting more on localization of inpainted regions, MaskCLIP and DeCLIP \cite{wang2025opensdi, smeu2025declip} combine the CLIP ViT with pixel decoders to achieve their objective.

\textbf{Alternative Image Representations for Deepfake Detection.}
Various works \cite{tan2024dio, tan2024freqnet, frank2020leveragingfreq, tan2024npr} explore the effectiveness of frequency domain and other images representations for more generalization in the deepfake detection task. Frank et al. \cite{frank2020leveragingfreq} shows that the discrete cosine transform (DCT) spectrum of GAN-generated images illustrates a grid-like pattern due to the nature of upsampling operations that GANs employ. FreqNet \cite{tan2024freqnet} adapts a classifier design to operate on the frequency information by enhancing the respective frequency features within the channel and spatial dimensions. On the other hand, DIO \cite{tan2024dio} studies the effect of non-trainable filters on deepfake detection, and discovers that a multi-filter cascade design can enhance the performance of the detector on unseen generators due to the suppression of generator-specific color content in the pixel space.

\textbf{Dual-Representation Approaches.}
Prior works \cite{chen2021mvssnet, kwon2022catnet, guillaro2023trufor, wang2022objectformer} adapt a dual-representation design to target on the manipulation detection task \cite{novozamsky2020imd2020, mahfoudi2019defacto, dong2013casia}. 
MVSS-Net \cite{chen2021mvssnet} utilizes a dual-branch approach to emphasize on edge and noise information for learning semantic-agnostic features. CAT-Net \cite{kwon2022catnet} implements an RGB-DCT dual-branch design with a concatenation-based fusion strategy. TruFor \cite{guillaro2023trufor} learns a joint RGB-noise representation on a shared encoder, and derives anomaly and confidence maps from the encoded features.

In summary, competitive detection strategies can be categorized into three main groups: semantic-driven methods leveraging CLIP, artifact-driven methods based on alternative representations, and dual-representation methods. Each group provides valuable insights but also faces clear limitations: CLIP-based approaches underexploit fine-grained artifacts, frequency- or filter-based methods discard semantics, and existing dual-representation approaches, while effective against manual or GAN-based manipulations, have been proven inadequate in detecting LDM-generated or -inpainted images \cite{wang2025opensdi}.

% %
\name{} is designed to bridge these gaps. By explicitly disentangling semantic and artifact features in a dual-encoder framework and fusing them through a progressive decoder, we integrate the complementary strengths of CLIP-based and artifact-based paradigms into an effective dual-representation approach. This combination allows \name{} to generalize robustly across LDM variants, including challenging inpainting scenarios, thereby setting a new state-of-the-art.
\section{Method}
\label{sec:method}

In this section, we outline the respective modules of \name{}, as illustrated in Figure \ref{fig:method}.
First, a text prompt is constructed for contrastive image-text learning. Next, the LoRA-enabled semantic encoder is used for semantic feature extraction, while the artifact encoder extracts multi-level high resolution artifact features from a content-agnostic view of the image. Subsequently, the progressive decoder performs feature fusion by incorporating the artifact features through cross-attention to refine the semantic feature vector. For training, the total loss term consists of a contrastive loss term and two binary classification loss terms. In the following sections, we provide a detailed description of each module, in addition to the training objective.

\subsection{Text Prompt Construction}
We follow a similar approach to C2P-CLIP \cite{tan2025c2pclip} for preparing the text prompts. To guide the model towards subtle differences between real and generated images, we inject both semantic content and fake-type information into the prompts. Specifically, given a sample image \(x_{i}\) and its label \(y_{i} \in \{0,1\}\) from a dataset of real and generated images \(X\), where \(y=1\) indicates the image is generated and \(y=0\) indicates the image is real, we construct a caption \(c_{i}\) for \(x_{i}\) as:
%
%\[
\begin{equation}
\label{eq:text_cap}
    c_{i}= 
\begin{cases}
    'REAL:'+ cc_{i},        & y = 0\\
    'FAKE-'+ ftc_{i}+':'+cc_{i},              & y = 1
\end{cases}
\end{equation}
%\]
%
where \(cc_{i}\) denotes the content caption of the image, generated using a frozen image captioning model, and \(ftc_{i}\) the sub-caption describing the fake-type of the image (e.g. 'Stable Diffusion generated', 'Flux inpainted'). This process of concept injection into the text domain enables the model to refine its image embedding space to better match the dissimilarities expressed in the text embedding space. The caption \(c_{i}\) is then tokenized and encoded into the text feature vector \(t_{i}\) via the frozen CLIP \cite{radford2021clip} text encoder. %

\subsection{Semantic Encoder}
For extracting semantic features, we leverage the pretrained CLIP ViT visual encoder \cite{radford2021clip}, combined with Low-Rank Adaptation (LoRA) \cite{zanella2024loravit}.
In essence, given input image \(x_{i}\), we compute the respective semantic feature vector \(f_{s,i}\) as:
\begin{equation}
\label{eq:semantic_ft}
\centering
{f_{s,i}} = {\mathcal{E}_{sem}(x_{i}), \in \mathbb{R}^{q}},
\end{equation}
where \(\mathcal{E}_{sem}\) denotes the LoRA-tuned CLIP semantic encoder, and \(q\) the embedding dimension of the extracted semantic features \(f_{s,i}\). The feature vector corresponds to the \(cls\) token containing global semantic information computed by the CLIP ViT. To effectively avoid compromising the rich embedding space of the pretrained semantic encoder, while at the same time aligning it closer towards the deepfake detection task, we employ LoRA finetuning of the query, key, and value parameters across all layers within the CLIP ViT. This strategy not only reduces the number of trainable parameters, but also mitigates catastrophic forgetting, which is crucial for maintaining strong generalization to unseen LDMs. We equip the semantic encoder with an auxiliary classifier \(aux_{cls}\) to obtain more direct learning signals for LoRA finetuning.
In Section \ref{sec:abls}, we examine the effect of various ViT models on downstream detection performance, and analyze the influence of LoRA finetuning on aligning semantic features.

\subsection{Artifact Encoder and Content-Agnostic Filters}
In order to extract features pertaining to artifacts within the input image \(x_{i}\), we first initialize a set of non-trainable content-agnostic filters (CAF).
Following a similar approach to Tan et al. \cite{tan2024dio}, we employ a two-filter cascade configuration to suppress color information; a Sobel filter, followed by a randomly-initialized \(1 \times 1\) convolution layer. 
The input image is passed through CAF to produce the filtered image \(x'_{i}\). This step ensures that semantic content is suppressed, allowing the artifact encoder to focus on subtle inconsistencies (e.g. discontinuous edges) that are otherwise difficult to detect.
For computing the set of hierarchical artifact features \(F_{a,i}\) from \(x'_{i}\), we utilize a trainable off-the-shelf vision network to act as the artifact encoder \(\mathcal{E}_{art}\). 
The resulting artifact feature set \(F_{a,i}\) follows a local-to-global correspondence, and employs \(M\) levels of features, extracted from different spatial blocks of the artifact encoder network \(\mathcal{E}_{art}\). As such, the artifact encoding process can be described as:
\begin{equation}
\label{eq:artifact_ft}
\centering
{F_{a,i}} = \mathcal{E}_{art}(\text{CAF}(x_{i})) = \{f_{a,1,i},...,f_{a,M,i}\},
\end{equation}
In contrast to Tan et al. \cite{tan2024dio}, where the CAF-equipped encoder operates in standalone fashion, our artifact encoder design serves a complimentary role to the semantic encoder, ensuring coverage of both semantic color information and low-level artifacts.
We explore different CNN and transformer-based vision networks and their compatibility with CAF in Section \ref{subsec:art_enc_abl}.

\subsection{Progressive Fusion Decoder}
For decoding the semantic feature vector \(f_{s,i}\) and the artifact feature set \(F_{a,i}\), we employ a transformer-based progressive fusion decoder. In particular, multiple cross-attention operations are utilized to fuse together the semantic and artifact features. We deliberately adopt cross-attention instead of late fusion or concatenation \cite{kwon2022catnet}, as it enables progressive refinement of the semantic feature with local-to-global artifact features. First, each of the individual \(m\) artifact feature vectors \(f_{a,m,i} \in F_{a,i}\) is projected into a unified shape \(\mathbb{R}^{q \times q}\) using respective projection layers:
\begin{equation}
\label{eq:decoding_ft}
\centering
{f'_{a,m,i}} = Conv2D_{m}(f_{a,m,i}),
\end{equation}
where \(f'_{a,m,i}\) denotes the \(m\)'th projected artifact feature vector, and \(Conv2D_{m}\) the corresponding convolution layer used for feature projection.
Subsequently, the semantic feature vector \(f_{s,i}\) and the projected artifact vector \(f'_{a,m,i}\) are transformed into the query vector \(Q\), and the key and value vectors \(K,V\), respectively, using affine linear transformation layers. The decoder stage \(\mathcal{D}_{m}\) then executes cross-attention using the resulting \(Q,K,V\) vectors to obtain a fused query vector \(Q_{m}\) :
\begin{equation}
\label{eq:decoding_ft2}
\centering
{Q_{m} = \mathcal{D}_{m}(Q_{m-1}, K_{m}, V_{m})}
\end{equation}
\begin{equation}
\label{eq:decoding_ft3}
\centering
{\mathcal{D}_{m}(Q_{m-1}, K_{m}, V_{m}) = \sigma(\frac{Q_{m-1}K^{T}_{m}}{\sqrt{d_{k}}})V_{m},}
\end{equation}
where \(d_{k}\) denotes the attention operation scale and $\sigma$ denotes softmax activation.
Contrary to MaskCLIP's \cite{wang2025opensdi} fusion strategy, which operates on an RGB-only basis, our decoder design enables multi-representation fusion between semantic and artifact features, leading to a highly discriminative joint feature space.
After obtaining the last fused query vector \(Q_{M}\), the output vector \(v_{i}\) is constructed by projecting \(Q_{M}\) into the image-text space. \(v_{i}\) is utilized for both contrastive learning and obtaining the final binary classification score via a classifier head.

\subsection{Training Objective}
\label{tra_obj}
During training, we employ both binary classification loss \(\mathcal{L}_{bce}\), and contrastive loss \(\mathcal{L}_{con}\) for optimization. In addition, we include the auxiliary classification loss \(\mathcal{L}_{aux}\) for optimizing the semantic encoder via the output of the auxiliary classifier \(aux_{cls}\). The contrastive loss is calculated as:

\begin{equation}
\label{eq:cont_loss}
\centering
\mathcal{L}_{con} = \frac{\mathcal{L}_{ce}(\mathbf{L}_{img}, \mathbf{Y_{gt}})+\mathcal{L}_{ce}(\mathbf{L}_{txt}, \mathbf{Y_{gt}})}{2},
\end{equation}
where \(\mathcal{L}_{ce}\) indicates cross entropy loss and \(\mathbf{L}_{img}\) denotes the logits per image, obtained by calculating the cosine similarity between the output image feature vector \(v_{i}\) and the text feature vector \(t_{i}\), \(\mathbf{L}_{txt}\) the logits per text, which is obtained by transposing \(\mathbf{L}_{img}\), and \(\mathbf{Y_{gt}}\) the ground truth indices of the input batch.
The full loss value \(\mathcal{L}\) is then calculated as:
\begin{equation}
\label{eq:full_loss}
\centering
\mathcal{L} = \mathcal{L}_{con} + \lambda_{bce}\mathcal{L}_{bce} + \lambda_{aux}\mathcal{L}_{aux},
\end{equation}
where \(\lambda_{bce}\) and \(\lambda_{aux}\) indicate the scaling factors for binary classification loss and auxiliary classification loss, respectively. Here, the contrastive term stabilizes the image–text embedding space, while the classification terms ensure task-specific optimization, making the two objectives complementary.

\section{Evaluations}
\label{sec:exps}

\begin{table*}[t]
\caption{Main evaluation results of \name{} on the OpenSDI benchmark \cite{wang2025opensdi}, using a CLIP-pretrained ViT-L/14 \cite{radford2021clip} for semantic feature extraction at 224\textsuperscript{2} px or 336\textsuperscript{2} px (*) input resolution. Bold indicates the best result, underlined denotes the second best.}
\centering
\resizebox{\textwidth}{!}{%
\begin{tabular}{lcccccccccccc}
\toprule
 \multirow{2}{*}{\textbf{Method}} & \multicolumn{2}{c}{\textbf{SD1.5}} & \multicolumn{2}{c}{\textbf{SD2.1}} & \multicolumn{2}{c}{\textbf{SDXL}} & \multicolumn{2}{c}{\textbf{SD3}} & \multicolumn{2}{c}{\textbf{Flux}} & \multicolumn{2}{c}{\textbf{Mean}} \\ \cmidrule(lr){2-3} \cmidrule(lr){4-5} \cmidrule(lr){6-7} \cmidrule(lr){8-9} \cmidrule(lr){10-11} \cmidrule(lr){12-13}
 & F1 & Acc & F1 & Acc & F1 & Acc & F1 & Acc & F1 & Acc & F1 & Acc \\
\midrule
CNNDet \cite{wang2020cnn}                & 84.60 & 85.04 & 71.56 & 75.94 & 59.70 & 68.72 & 56.27 & 67.08 & 35.72 & 57.57 & 61.57 & 70.87 \\
GramNet \cite{liu2020gramnet}            & 80.51 & 80.35 & 74.01 & 76.66 & 65.28 & 70.76 & 64.35 & 70.29 & 52.00 & 63.37 & 67.23 & 72.29 \\
FreqNet \cite{tan2024freqnet}            & 75.88 & 77.70 & 60.97 & 68.37 & 53.15 & 64.02 & 53.50 & 64.37 & 38.47 & 57.08 & 56.39 & 66.31 \\
NPR \cite{tan2024npr}                    & 79.41 & 79.28 & 81.67 & 81.84 & 72.12 & 74.28 & 73.43 & 75.47 & 67.62 & 71.36 & 74.85 & 76.45 \\
UniFD \cite{ojha2023unifd}               & 77.45 & 77.60 & 80.62 & 81.92 & 70.74 & 74.83 & 71.09 & 75.17 & 61.10 & 69.06 & 72.20 & 75.72 \\
RINE \cite{koutlis2024rine}              & 91.08 & 90.98 & 87.47 & 88.12 & 73.43 & 78.76 & 72.05 & 76.78 & 55.86 & 67.02 & 75.98 & 80.33 \\
MVSS-Net \cite{chen2021mvssnet}          & 93.47 & 93.65 & 79.27 & 82.33 & 59.85 & 70.42 & 62.80 & 72.13 & 27.59 & 56.78 & 64.60 & 75.06 \\
CAT-Net \cite{kwon2022catnet}            & \textbf{96.15} & \underline{96.15} & 79.32 & 82.46 & 64.76 & 73.34 & 65.26 & 73.61 & 22.66 & 55.26 & 65.63 & 76.16 \\
PSCC-Net \cite{liu2022psccnet}           & \underline{96.07} & 96.14 & 76.85 & 80.94 & 55.70 & 68.81 & 59.78 & 70.89 & 51.77 & 67.04 & 68.03 & 76.76 \\
ObjectFormer \cite{wang2022objectformer} & 71.72 & 75.22 & 66.79 & 72.55 & 49.19 & 62.92 & 48.32 & 62.54 & 37.92 & 58.05 & 54.79 & 66.26 \\
TruFor \cite{guillaro2023trufor}         & 90.12 & \textbf{97.73} & 35.93 & 55.62 & 58.04 & 66.41 & 59.73 & 67.51 & 49.12 & 61.62 & 58.59 & 69.78 \\
DeCLIP \cite{smeu2025declip}             & 80.68 & 78.31 & 84.02 & 82.77 & 70.69 & 70.55 & 69.93 & 68.40 & 51.77 & 65.61 & 71.42 & 73.13 \\
IML-ViT \cite{ma2023imlvit}              & 94.47 & 75.73 & 69.70 & 61.19 & 40.98 & 49.95 & 44.69 & 51.25 & 18.20 & 43.62 & 53.61 & 56.35 \\
MaskCLIP \cite{wang2025opensdi}          & 92.64 & 92.72 & 88.71 & 89.45 & 78.02 & 81.22 & 73.07 & 78.01 & 56.49 & 68.50 & 77.79 & 81.98 \\
\midrule
\name{} (ours)                         & 85.40 & 85.00 & \underline{92.90} & \underline{93.07} & \underline{91.42} & \underline{91.72} & \underline{90.52} & \underline{90.99} & \underline{77.73} & \underline{80.97} & \underline{87.59} & \underline{88.35} \\
\name{}\textsuperscript{*} (ours)                         & 85.50 & 84.96 & \textbf{93.41} & \textbf{93.53} & \textbf{92.02} & \textbf{92.25} & \textbf{92.64} & \textbf{92.86} & \textbf{79.30} & \textbf{82.06} & \textbf{88.57} & \textbf{89.13} \\
\bottomrule
\end{tabular}
}
\label{tab:evaluation}
\end{table*}

We evaluate and compare \name{}'s performance against prior works on the recently published OpenSDI benchmark \cite{wang2025opensdi}. We pick OpenSDI due to its uniqueness in addressing aspects other datasets do not fully consider, namely user preference diversity, inclusion of the latest LDMs (e.g. Stable Diffusion 3, Flux), and integration of inpainting alongside full-image generation. To further demonstrate the applicability of \name{}, we also conduct experiments in limited-data and image corruption regimes. Lastly, we perform thorough ablation studies to better understand the impact of the individual modules of our method.

\subsection{Implementation}
To prepare the text prompt for contrastive learning, we use ClipCap \cite{mokady2021clipcap} to generate the content caption. We utilize the ViT-L/14 CLIP \cite{radford2021clip} pretrained model for semantic feature extraction at either 224\textsuperscript{2}px or 336\textsuperscript{2}px input resolution. For LoRA finetuning, we set \(\text{rank}=8\), \(\alpha=8\), \(\text{dropout}=0.5\), and flag all \(Q\),\(K\), and \(V\) parameters across all CLIP ViT layers for finetuning. Unless otherwise stated, we employ a ResNet101 \cite{he2016resnet} as the artifact encoder network, with \(m=3\) levels of features extracted for feature fusion. We use the AdamW optimizer with an iteration-based scheduler and set the learning rate at \(1e-4\), weight decay at \(1e-2\), beta range at \((0.9, 0.999)\), batch size of 64, 5000 total iterations, with 500 warm-up iterations at a minimum learning rate of \(2e-6\). The loss scaling factors \(\lambda_{bce}\) and \(\lambda_{aux}\) are set to 1.0 and 0.5, respectively. For all our configurations, a single Nvidia H100 GPU is used.

\subsection{State-of-the-Art Comparison} 
For a fair comparison against prior works, we train \name{} on the Stable Diffusion 1.5 training set of OpenSDI, consisting of 200k real/generated images, and evaluate on the 5 individual test sets encompassing SD1.5, SD2.1, SDXL, SD3, and Flux models, where each test-set contains 20k real/generated images. 

In Table \ref{tab:evaluation}, we compare \name{}'s F1 and accuracy scores against prior works. Our proposed method achieves substantial improvements across the board, outperforming MaskCLIP \cite{wang2025opensdi} by more than 10\% absolute improvement in mean F1 score. Moreover, while reproducing MaskCLIP's results, we experienced a much longer training time, amounting to around 44 GPU-hours (approximately 11 hours across 4 H100 GPUs) to converge using their default configuration. In contrast, \name{} needs only 3.5 GPU-hours to converge. Although \name{} may not achieve the best scores in same-generator evaluation, it showcases remarkable generalization to unseen LDMs. Most notably, \name{} is the only model capable of reaching over 90\% on SD2.1, SDXL, SD3, and over 79\% on Flux in F1 score. 

\subsection{Performance in Limited-Data Scenarios} 
\begin{figure}[t]
\centering
\includegraphics[width=0.6\linewidth]{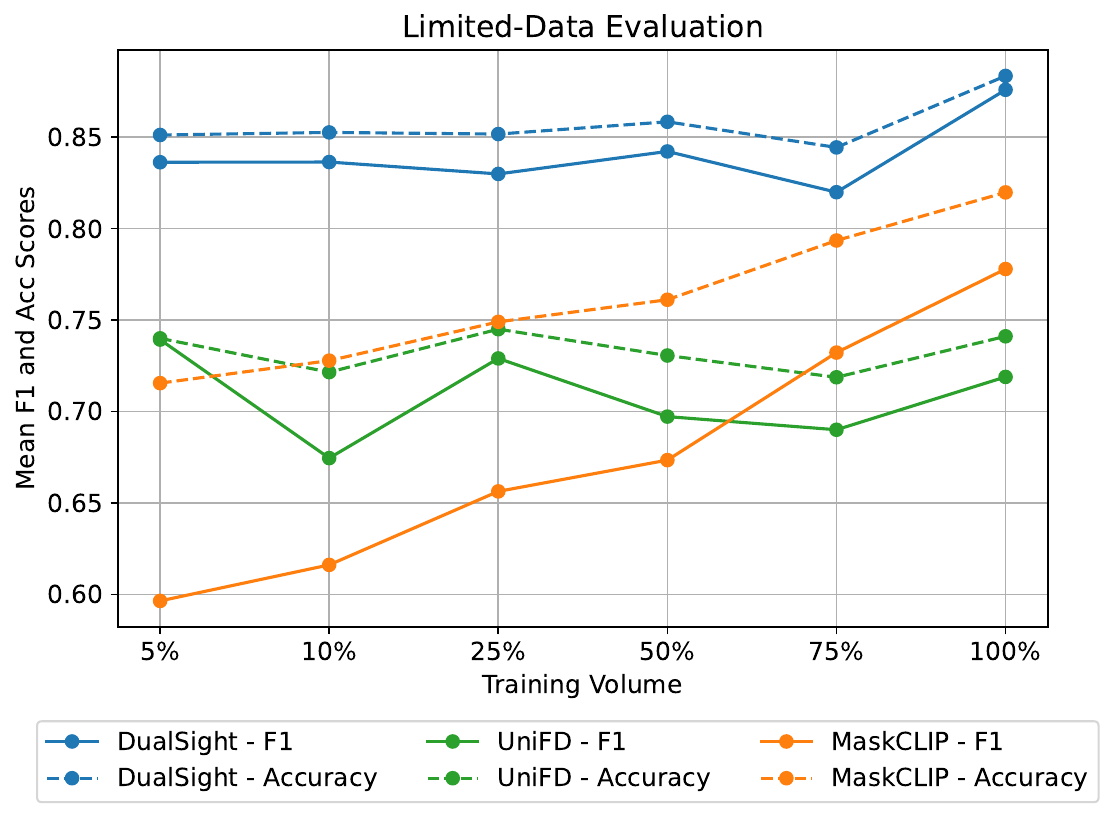}
\caption{Mean F1 and accuracy scores of \name{} in limited-data scenarios against MaskCLIP \cite{wang2025opensdi} and UniFD \cite{ojha2023unifd}. The proportional training volume is taken from the original OpenSDI training set \cite{wang2025opensdi}.}
\label{fig:limited_data_scores}
\end{figure}
Many state-of-the-art image generation models are closed-source, and can only be accessed via API. Therefore, only a small number of images can be generated for training purposes. 
This necessitates a strong generalization ability from detector models when training data volume is limited. To this end, we evaluate \name{} on OpenSDI, where we vary the percentage of the total training volume. Specifically, we set the training volume to 5\%, 10\%, 25\%, 50\%, 75\%, and 100\% of the original training set. We compare \name{}'s performance in those scenarios against previous works \cite{wang2025opensdi, ojha2023unifd} in Figure \ref{fig:limited_data_scores}. \name{} shows impressive generalization ability, and achieves state-of-the-art in F1 and accuracy scores with only 5\% of the original training volume. This improvement can be attributed to 1) the inclusion of LoRA finetuning of CLIP \cite{zanella2024loravit}, effectively aligning CLIP's semantic embedding space to the detection task, without overfitting to the training distribution, and 2) high resolution, content-agnostic artifact features enabling the model to generalize well to unseen diffusion models.

\subsection{Robustness Evaluation}
\begin{figure}[t]
\centering
\includegraphics[width=\linewidth]{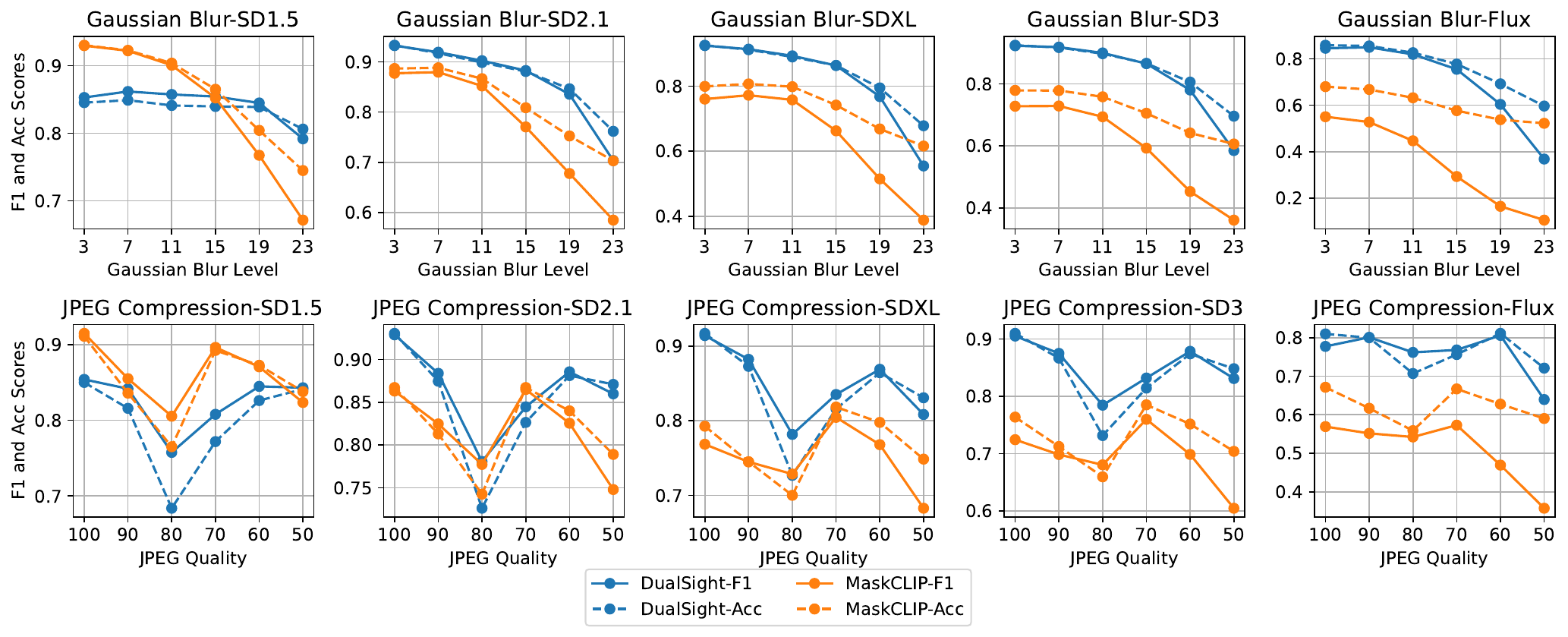}
\caption{F1 and accuracy scores of \name{} under varying intensity levels of Gaussian blur (top row) and JPEG-compression (bottom row), in comparison to MaskCLIP \cite{wang2025opensdi}.}
\label{fig:corruption_scores}
\end{figure}

We asses \name{} under varying intensity levels of Gaussian blur and JPEG compression and compare against MaskCLIP \cite{wang2025opensdi}. As shown in Figure \ref{fig:corruption_scores}, \name{} provides more consistent performance, sustaining notably higher F1 scores and competitive accuracy even at severe corruption levels. While MaskCLIP experienced a marked degradation in performance, particularly under heavy Gaussian blur in the Stable Diffusion 1.5 test sets, \name{} exhibited only a gradual decline, indicating its strong capacity to capture stable, corruption-resistant features. However, one can observe a sharp decline in accuracy around 80\% JPEG-quality, most noticed on Stable Diffusion test sets. We speculate that this decline is the result of the block-effect introduced by JPEG compression \cite{li2025jpegcomp}. At 80\% compression, the block-effect can introduce compression artifacts that heavily resemble artifacts introduced by Stable Diffusion inpaints, which leads to degraded detection performance on the respective test sets. We leave the investigation of this phenomenon to future work.
% We speculate that this anomaly, which is more noticeable on Stable Diffusion test sets, may be caused by a significant feature distribution overlap between real and generated images. This overlap covers the widest area within the feature space when images are compressed to around 80\% JPEG-quality. We leave the investigation of this phenomenon to future work.
\subsection{Ablation Studies}
\label{sec:abls}

\begin{table*}[t]
\caption{Main ablation study. We evaluate the effect of LoRA finetuning, contrastive learning, artifact encoding, content-agnostic filters (CAF), and high-resolution artifact features (High-Res Art.) on OpenSDI \cite{wang2025opensdi}. We also investigate the the effect of training without contrastive learning on the overall approach.}
\centering
\resizebox{\textwidth}{!}{%
\begin{tabular}{lcccccccccccc}
\toprule
 \multirow{2}{*}{\textbf{Step}} & \multicolumn{2}{c}{\textbf{SD1.5}} & \multicolumn{2}{c}{\textbf{SD2.1}} & \multicolumn{2}{c}{\textbf{SDXL}} & \multicolumn{2}{c}{\textbf{SD3}} & \multicolumn{2}{c}{\textbf{Flux}} & \multicolumn{2}{c}{\textbf{Mean}} \\ \cmidrule(lr){2-3} \cmidrule(lr){4-5} \cmidrule(lr){6-7} \cmidrule(lr){8-9} \cmidrule(lr){10-11} \cmidrule(lr){12-13}
 & F1 & Acc & F1 & Acc & F1 & Acc & F1 & Acc & F1 & Acc & F1 & Acc \\
\midrule
Baseline \cite{ojha2023unifd} &    76.05 & 75.97 & 76.81 & 77.86 & 65.56 & 69.95 & 74.65 & 76.27 & 66.37 & 70.51 & 71.89 & 74.11 \\
\hspace{1mm} + LoRA-FT &           70.49 & 72.70 & 80.43 & 81.61 & 78.75 & 80.31 & 74.13 & 76.98 & 64.34 & 70.46 & 73.63 & 76.41 \\
\hspace{1mm} + Cont. Learning &           79.62 & 81.22 & 80.63 & 82.95 & 75.17 & 79.08 & 71.46 & 76.64 & 48.14 & 64.06 & 71.00 & 76.79 \\
\hspace{1mm} + Artifact Encoder &  75.88 & 76.72 & 81.08 & 82.20 & 79.24 & 80.70 & 75.69 & 78.21 & 56.43 & 65.95 & 73.66 & 76.75 \\
\hspace{1mm} + CAF &               76.65 & 77.81 & 82.12 & 83.17 & 78.41 & 80.35 & 76.74 & 79.11 & 61.33 & 69.11 & 75.05 & 77.91 \\
\hspace{1mm} + High-Res Art. &     \textbf{85.40} & \textbf{85.00} & \textbf{92.90} & \textbf{93.07} & \textbf{91.42} & \textbf{91.72} & \textbf{90.52} & \textbf{90.99} & 77.73 & 80.97 & \textbf{87.59} & \textbf{88.35} \\
\hspace{1mm} $-$ Cont. Learning &  84.14 & 82.70 & 91.37 & 91.03 & 90.78 & 90.51 & 90.30 & 90.12 & \textbf{80.46} & \textbf{81.75} & 87.41 & 87.22 \\
\bottomrule
\end{tabular}
}
\label{tab:main_abls}
\end{table*}

\begin{table*}[t]
\caption{Performance of different LoRA-finetuned \cite{zanella2024loravit} CLIP \cite{radford2021clip} ViT encoders on OpenSDI-test benchmark \cite{wang2025opensdi}. We employ ResNet101 \cite{he2016resnet} as the artifact encoder. @336\textsuperscript{2}px denotes the higher resolution version of the respective model.}
\centering
\resizebox{\textwidth}{!}{%
\begin{tabular}{lcccccccccccc}
\toprule
 \multirow{2}{*}{\textbf{Variant}} & \multicolumn{2}{c}{\textbf{SD1.5}} & \multicolumn{2}{c}{\textbf{SD2.1}} & \multicolumn{2}{c}{\textbf{SDXL}} & \multicolumn{2}{c}{\textbf{SD3}} & \multicolumn{2}{c}{\textbf{Flux}} & \multicolumn{2}{c}{\textbf{Mean}} \\ \cmidrule(lr){2-3} \cmidrule(lr){4-5} \cmidrule(lr){6-7} \cmidrule(lr){8-9} \cmidrule(lr){10-11} \cmidrule(lr){12-13}
 & F1 & Acc & F1 & Acc & F1 & Acc & F1 & Acc & F1 & Acc & F1 & Acc \\
\midrule
ViT-B/16       &    81.22 & 81.21 & 90.43 & 90.67 & 88.44 & 88.85 & 88.42 & 88.92 & 79.51 & 81.82 & 85.60 & 86.29 \\
ViT-B/32       &    78.71 & 78.89 & 86.84 & 87.43 & 85.06 & 85.94 & 85.13 & 86.09 & 77.37 & 80.05 & 82.62 & 83.68 \\
ViT-L/14       &    85.40 & \textbf{85.00} & 92.90 & 93.07 & 91.42 & 91.72 & 90.52 & 90.99 & 77.73 & 80.97 & 87.59 & 88.35 \\
ViT-L/14@336\textsuperscript{2}px &    \textbf{85.50} & 84.96 & \textbf{93.41} & \textbf{93.53} & \textbf{92.02} & \textbf{92.25} & \textbf{92.64} & \textbf{92.86} & \textbf{79.30} & \textbf{82.06} & \textbf{88.57} & \textbf{89.13}   \\
\bottomrule
\end{tabular}
}
\label{tab:sem_enc_abls}
\end{table*}

\begin{table*}[t]
\caption{Performance of of CNN \cite{he2016resnet} and transformer-based \cite{ebert2023plg,liu2021swin} architectures for artifact encoding on OpenSDI \cite{wang2025opensdi}. Pretraining (PT) is done on ImageNet-1k \cite{deng2009imagenet}.}
\centering
\resizebox{\textwidth}{!}{%
\begin{tabular}{lll*{12}{c}}
\toprule
\multicolumn{2}{l}{\textbf{Artifact}} & \multirow{2}{*}{\textbf{PT}} & \multicolumn{2}{c}{\textbf{SD1.5}} & \multicolumn{2}{c}{\textbf{SD2.1}} & \multicolumn{2}{c}{\textbf{SDXL}} & \multicolumn{2}{c}{\textbf{SD3}} & \multicolumn{2}{c}{\textbf{Flux}} & \multicolumn{2}{c}{\textbf{Mean}} \\
\cmidrule(lr){4-5} \cmidrule(lr){6-7} \cmidrule(lr){8-9} \cmidrule(lr){10-11} \cmidrule(lr){12-13} \cmidrule(lr){14-15}
\multicolumn{2}{l}{\textbf{Encoder}} & & F1 & Acc & F1 & Acc & F1 & Acc & F1 & Acc & F1 & Acc & F1 & Acc \\

\midrule
\multirow{4}{*}{\rotatebox{90}{Swin \cite{liu2021swin}}} & \multirow{2}{*}{Tiny} & \ding{55}  & 84.61 & 85.09 & 88.19 & 89.18 & 85.34 & 86.91 & 82.82 & 85.04 & 61.86 & 71.73 & 80.57 & 83.59 \\
& & \ding{51} & 84.43 & 84.98 & 89.17 & 89.92 & 86.92 & 88.06 & 84.59 & 86.29 & 66.70 & 74.18 & 82.36 & 84.69 \\ \cmidrule(lr){2-15}
  & \multirow{2}{*}{Small} & \ding{55}  & 84.04 & 84.07 & 91.83 & 92.13 & 90.29 & 90.75 & 88.78 & 89.53 & 75.26 & 79.29 & 86.04 & 87.13 \\
& & \ding{51} & 83.64 & 83.29 & 88.14 & 89.08 & 85.22 & 86.72 & 82.59 & 84.80 & 65.24 & 73.46 & 80.97 & 83.63 \\
\midrule
\multirow{4}{*}{\rotatebox{90}{PLG-ViT \cite{ebert2023plg}}} & \multirow{2}{*}{Tiny} & \ding{55}  & 84.01 & 84.34 & 89.76 & 90.44 & 88.11 & 89.02 & 85.65 & 87.12 & 69.04 & 75.64 & 83.31 & 85.31 \\
& & \ding{51} & 85.11 & 85.51 & 91.04 & 91.54 & 88.20 & 89.12 & 87.25 & 88.42 & 72.58 & 77.85 & 84.84 & 86.49 \\ \cmidrule(lr){2-15}
 & \multirow{2}{*}{Small} & \ding{55}  & \textbf{86.33} & \textbf{86.23} & 91.98 & 92.30 & 90.18 & 90.72 & 88.92 & 89.69 & 72.56 & 77.62 & 85.99 & 87.31 \\
& & \ding{51} & 85.53 & 85.90 & 90.47 & 91.06 & 87.75 & 88.77 & 86.13 & 87.52 & 67.85 & 74.96 & 83.55 & 85.64 \\
\midrule
\multirow{4}{*}{\rotatebox{90}{ResNet \cite{he2016resnet}}}  & \multirow{2}{*}{-50}  & \ding{55}  & 82.98 & 83.24 & 90.02 & 90.54 & 88.79 & 89.45 & 85.56 & 86.91 & 72.63 & 77.54 & 84.00 & 85.54 \\
& & \ding{51} & 82.78 & 83.32 & 89.27 & 90.05 & 86.61 & 87.86 & 85.19 & 86.80 & 68.87 & 75.59 & 82.55 & 84.72 \\ \cmidrule(lr){2-15}
& \multirow{2}{*}{-101} & \ding{55}  & 85.40 & 85.00 & \textbf{92.90} & \textbf{93.07} & \textbf{91.42} & \textbf{91.72} & \textbf{90.52} & \textbf{90.99} & \textbf{77.73} & \textbf{80.97} & \textbf{87.59} & \textbf{88.35} \\
&  &\ding{51} & 84.08 & 84.09 & 91.58 & 91.93 & 90.56 & 91.03 & 88.96 & 89.73 & 76.33 & 80.11 & 86.30 & 87.38 \\
\bottomrule
\end{tabular}%
}
\label{tab:art_enc_abl}
\end{table*}

\begin{table*}[t]
\caption{Ablation study on the number of artifact feature levels and respective decoder stages (\(M\)) used for feature fusion in the progressive decoder. }
\centering
\resizebox{\textwidth}{!}{%
\begin{tabular}{l*{12}{c}}
\toprule
\multirow{2}{*}{\textbf{\#Stages}} & \multicolumn{2}{c}{\textbf{SD1.5}} & \multicolumn{2}{c}{\textbf{SD2.1}} & \multicolumn{2}{c}{\textbf{SDXL}} & \multicolumn{2}{c}{\textbf{SD3}} & \multicolumn{2}{c}{\textbf{Flux}} & \multicolumn{2}{c}{\textbf{Mean}} \\
\cmidrule(lr){2-3} \cmidrule(lr){4-5} \cmidrule(lr){6-7} \cmidrule(lr){8-9} \cmidrule(lr){10-11} \cmidrule(lr){12-13}
& F1 & Acc & F1 & Acc & F1 & Acc & F1 & Acc & F1 & Acc & F1 & Acc \\
\midrule
\(M\)=2 & 84.98 & 84.12 & 91.95 & 91.95 & \textbf{91.80} & \textbf{91.83} & 90.17 & 90.40 & \textbf{79.25} & \textbf{81.46} & \textbf{87.63} & 87.95 \\
                                           \(M\)=3 & 85.40 & 85.00 & \textbf{92.90} & \textbf{93.07} & 91.42 & 91.72 & \textbf{90.52} & \textbf{90.99} & 77.73 & 80.97 & 87.59 & \textbf{88.35} \\
                                           \(M\)=4 & \textbf{85.48} & \textbf{85.18} & 92.63 & 92.83 & 90.41 & 90.82 & 89.93 & 90.49 & 76.55 & 80.09 & 87.00 & 87.88 \\
\bottomrule
\end{tabular}%
}
\label{tab:dec_stgs_abls}
\end{table*}

In this section, we examine the influence of individual design steps on detection performance. First, we adopt a frozen CLIP ViT-L/14 \cite{radford2021clip} (224\textsuperscript{2}px input resolution) with a trainable linear classifier \cite{ojha2023unifd} as our baseline. We then investigate the effect of enabling LoRA finetuning of the CLIP ViT, as well as the effect of incorporating contrastive learning into training. Next, we probe the effect of the dual-encoder approach, the inclusion of content-agnostic filters (CAF), and the impact of high spatial resolution of artifact features. For obtaining high resolution artifact features, we resize the input image going into the artifact encoder to 512\textsuperscript{2}px instead of the default 224\textsuperscript{2}px, resulting in additional spatial information per channel within the individual feature levels. At the end, we test the impact of training without contrastive learning on the overall approach.
From the results illustrated in Table \ref{tab:main_abls}, incorporating LoRA finetuning leads to 2\% boost in mean F1 score. Interestingly, equipping CAF to the artifact encoder boosts the mean F1 score by another 2\%. However, the biggest performance gain comes from utilizing high-resolution artifact features, improving the mean F1 score by more than 12\%. This simple change immensely helps the model capture fine-grained anomalies from generated or inpainted images. Incorporating contrastive learning does not produce reliable improvements with only a pretrained CLIP ViT; consistent benefits emerge only when it is integrated with the overall DualSight approach.
Next, we take a closer look at the effect of employing different ViT versions of CLIP for semantic feature encoding. We also assess the suitability of CNN and transformer-based vision networks for artifact encoding, and whether the number of decoding stages plays a role in boosting model performance. 

\subsubsection{Effect of CLIP ViT Variants on Semantic Encoding}
\label{subsec:clip_vit}

We examine the performance of four different CLIP ViT models as semantic encoders. In Table \ref{tab:sem_enc_abls}, ViT-L/14 shows a 2\% improvement in mean F1 score over ViT-B/16, with ViT-L/14@336\textsuperscript{2}px offering an additional 1\% boost. Interestingly, ViT-B/16 outperforms its 32px patch size counterpart by more than 3\%. This result is inline with our main ablation study in Table \ref{tab:main_abls}, where features of higher spatial resolutions outperform their lower-scaled, coarse counterparts. Here, a smaller patch size in the case of ViT-B/16 and ViT/L-14 provides more local detail, leading to accurate detection of subtle semantic inconsistencies.

\subsubsection{Artifact Encoder Networks}
\label{subsec:art_enc_abl}

We investigate six different CNN and transformer vision networks for artifact encoding; ResNet50, ResNet101 \cite{he2016resnet}, PLG-ViT-T, PLG-ViT-S \cite{ebert2023plg}, Swin-T and Swin-S \cite{liu2021swin}. We pick PLG-ViT to assess its local-global feature representation in capturing artifacts across multiple spatial feature levels. We also test whether ImageNet \cite{deng2009imagenet} pretraining is beneficial for artifact representation on filtered images. We present the result of this investigation in Table \ref{tab:art_enc_abl}. At a glance, the ResNet family of models pull slightly ahead of transformer models, with ResNet101 showing the best result. From the transformer models, Swin-S and PLG-ViT-S show the most promise, but lag behind ResNet101 when considering generalization to unseen diffusion models. Notably, ImageNet pretraining does not yield a consistent advantage in this configuration. To confirm this finding, we repeated this experiment using ViT-L/14@336\textsuperscript{2}px as the semantic encoder, and concluded with an average difference in mean F1 scores of +0.45\% narrowly favoring pretraining over no-pretraining.

\subsubsection{Artifact Feature Levels and Feature Decoding Stages}

For determining the number of artifact feature levels needed for effective semantic-artifact feature fusion, we test 3 different configurations where we vary the number of feature levels extracted from the artifact encoder (\(M=2,3,4\)), and employ an equal number of decoder stages. In Table \ref{tab:dec_stgs_abls}, we can establish that setting \(M\) to 2 or 3 leads to more optimal feature fusion, whereas expanding \(M\) to 4 to include the deepest feature level causes the decoding to shift its focus slightly towards lower resolution artifact features, causing a small drop in performance. We confirm this finding by repeating this experiment with a transformer-based artifact encoder \cite{ebert2023plg}, observing a similar drop in performance when \(M\) is set to 4 of around 0.7\% in mean F1 score.

\section{Conclusion}
\label{sec:conc} 
In this paper, we introduced \name{}, a dual-encoder framework that disentangles semantic cues from generation artifacts for reliable detection of LDM-generated and -inpainted images. Our central finding is that explicitly separating semantics from artifacts yields a far more discriminative embedding space, which is key to handling the rapidly evolving landscape of diffusion models. 
\textbf{Limitations and Future Work.} Although our approach shows remarkable robustness against blur corruptions, it is still susceptible to block artifacts introduced by JPEG compression \cite{li2025jpegcomp}. More investigation is needed regarding this phenomenon, and how to tackle general robustness of AI-generated image detectors, especially for inpainting detection. Furthermore, updating the semantic encoder from CLIP to more recent vision foundation models \cite{zhou2025broughtgun, Abdullah2026TAP} is proving to be a promising direction for enhancing dual-encoder detector designs.

 \subsubsection{Acknowledgments}
 This work was partially funded by the German Federal Agency for Breakthrough Innovation (SPRIN-D).
   
\bibliographystyle{splncs04}
\bibliography{main}

\end{document}